%% file: main.tex
\documentclass[letterpaper,10pt,journal,twoside]{IEEEtran}

\usepackage{graphicx} 
\graphicspath{{figs/}}
\usepackage{amsmath}
\usepackage{amssymb}
\usepackage{algorithm}
\usepackage{algpseudocode}
\usepackage{times}
\usepackage{array}
\usepackage{xcolor}
\usepackage{pifont}
\usepackage{multirow}
\usepackage{bm}
\usepackage{subcaption}
\usepackage{cite}
\usepackage{xurl}
\DeclareRobustCommand{\email}[1]{{\urlstyle{same}\Urlmuskip=0mu\url{#1}}}
\newlength{\floatLabelVSpace}
\newcommand{\floatlabelvspace}{\vspace{\floatLabelVSpace}}
\newcommand{\setfloatspacing}[2]{%
  \captionsetup[figure]{skip=#1, belowskip=0pt}%
  \captionsetup[table]{skip=#1, belowskip=0pt}%
  \setlength{\floatLabelVSpace}{#2}%
}
\setfloatspacing{1.6pt}{-1.9ex}
\makeatletter
\def\bstctlcite#1{%
  \@bsphack
  \@for\@citeb:=#1\do{%
    \edef\@citeb{\expandafter\@firstofone\@citeb}%
    \if@filesw
      \immediate\write\@auxout{\string\citation{\@citeb}}%
    \fi
  }%
  \@esphack
}

\makeatother

\newcommand{\figref}[1]{Fig.~\ref{#1}}
\newcommand{\tabref}[1]{Table~\ref{#1}}

\title{Stable Deformation Flight of Multilinked \\
Aerial Robots Near Ceilings Considering \\
Ceiling Effect and Rotor-to-Rotor Interference}

\author{%
Kazuki Tokunaga\textsuperscript{1},
Kazuki Sugihara\textsuperscript{1},
Eri Sawada\textsuperscript{1},
Ayano Miyamichi\textsuperscript{1},\\
Iori Yanokura\textsuperscript{1},
Kunio Kojima\textsuperscript{1},
and Kei Okada\textsuperscript{1}%
\thanks{Manuscript received: 21 July, 2026; Revised 10 October, 2026; Accepted 22 November, 2026. This paper was recommended for publication by Editor Giuseppe Loianno upon evaluation of the Associate Editor and Reviewers' comments. This work was supported by Council for Science, Technology and Innovation (CSTI), Cross-ministerial Strategic Innovation Promotion Program (SIP), ``Development of a Resilient Smart Network System against Natural Disasters'' Grant Number JPJ012289 (Funding agency: NIED), and by JST SICORP Grant Number JPMJSC24C3, Japan. \textit{(Corresponding author: Kazuki Tokunaga.)}}%
\thanks{\textsuperscript{1}The authors are with the JSK Robotics Laboratory,
Department of Mechano-Informatics,
Graduate School of Information Science and Technology,
The University of Tokyo, Tokyo 113-8656, Japan (e-mail: \email{tokunaga@jsk.imi.i.u-tokyo.ac.jp}; \email{sugihara@jsk.imi.i.u-tokyo.ac.jp}; \email{e-sawada@jsk.imi.i.u-tokyo.ac.jp}; \email{miyamichi@jsk.imi.i.u-tokyo.ac.jp}; \email{yanokura@jsk.imi.i.u-tokyo.ac.jp}; \email{k-kojima@jsk.imi.i.u-tokyo.ac.jp}; \email{k-okada@jsk.imi.i.u-tokyo.ac.jp}).}%
\thanks{Digital Object Identifier 10.1109/LRA.2026.3761575
}
}

\newif\ifcompactlayout
\compactlayouttrue

\ifcompactlayout

  \makeatletter
  \def\section{\@startsection{section}{1}{\z@}%
    {1.8ex plus .5ex minus .5ex}{.5ex plus .2ex minus .2ex}%
    {\normalfont\normalsize\centering\scshape}}
  \def\subsection{\@startsection{subsection}{2}{\z@}%
    {1.8ex plus .5ex minus .5ex}{.5ex plus .2ex minus .2ex}%
    {\normalfont\normalsize\itshape}}
  \makeatother

  \AddToHook{cmd/normalsize/after}{%
    \setlength{\abovedisplayskip}{4pt plus 1pt minus 1pt}%
    \setlength{\belowdisplayskip}{4pt plus 1pt minus 1pt}%
    \setlength{\abovedisplayshortskip}{0pt plus 1pt}%
    \setlength{\belowdisplayshortskip}{3pt plus 1pt minus 1pt}}

  \renewcommand{\baselinestretch}{0.98}
\fi

\begin{document}

\markboth{IEEE Robotics and Automation Letters. Preprint Version. Accepted November, 2026}%
{Tokunaga \MakeLowercase{\textit{et al.}}: Stable Deformation Flight of Multilinked Aerial Robots Near Ceilings}

\flushbottom
\bstctlcite{IEEEexample:BSTcontrol}

\newsavebox{\copyrightnoticebox}
\sbox{\copyrightnoticebox}{%
  \parbox[b]{\textwidth}{\normalfont\fontsize{6.5pt}{7.5pt}\selectfont\color[gray]{0.5}%
    \textcopyright~2026 IEEE. Personal use of this material is permitted.
    Permission from IEEE must be obtained for all other uses, in any current
    or future media, including reprinting/republishing this material for
    advertising or promotional purposes, creating new collective works,
    for resale or redistribution to servers or lists, or reuse of any
    copyrighted component of this work in other works.\par
  }%
}
\makeatletter
\def\@IEEEpubidpullup{0pt}
\makeatother
\IEEEpubid{\raisebox{-\dimexpr
  \ht\copyrightnoticebox+\dp\copyrightnoticebox+4pt\relax}[0pt][0pt]{%
  \usebox{\copyrightnoticebox}}}

\maketitle

\begin{abstract}
\input{src/abst.tex}
\end{abstract}


\input{src/intro.tex}
\input{src/related.tex}
\input{src/model.tex}
\input{src/control.tex}
\input{src/experiment.tex}
\input{src/conclusion.tex}

\bibliographystyle{IEEEtran}
\bibliography{main}

\end{document}

%% file: src/abst.tex
Near-ceiling flight is promising for tasks such as structural inspection and manipulation. Multilinked aerial robots can deform their bodies through joint motion, enabling flight and manipulation in confined spaces.
Exploiting this capability near a ceiling requires maintaining stable flight during deformation.
However, the ceiling effect and rotor-to-rotor interference cause rotor thrust to vary during deformation, making stable flight difficult.
In this study, we extend a two-rotor thrust-ratio model accounting for the ceiling effect and rotor-to-rotor interference to a multirotor system using a nearest-rotor approximation, in which only the nearest rotor is considered for each rotor, and use the extended model in a feedforward thrust-compensation stage downstream of the existing flight controller.
Experiments showed that the proposed method maintained stable flight and position tracking during deformation under near-ceiling conditions in which conventional methods failed to prevent ceiling collision.
Furthermore, we applied the proposed method to a ceiling-surface painting task requiring stable altitude tracking to maintain brush contact and achieved continuous painting.
To the best of our knowledge, this is the first demonstration of a multilinked aerial robot maintaining stable flight while deforming its body near a ceiling through compensation for both effects.

%% file: src/intro.tex
\section{INTRODUCTION}
\IEEEPARstart{M}{ultirotors} operating near ceilings have potential applications in structural inspection \cite{sanchez2017,jimenez2019}, aerial manipulation \cite{nishio2024}, and energy-efficient flight \cite{hsiao2018,hsiao2019}.
Unlike conventional multirotors with fixed body configurations, multilinked aerial robots can deform their bodies through joint motion to adapt to diverse environments and tasks.
This deformability has enabled multilinked aerial robots to maneuver in confined spaces \cite{zhao_semai_2018}, transport objects \cite{zhao2018,sawada2026}, and manipulate valves \cite{zhao2022}.
\begin{figure}[t]
    \centering
    \includegraphics[width=0.99\linewidth]{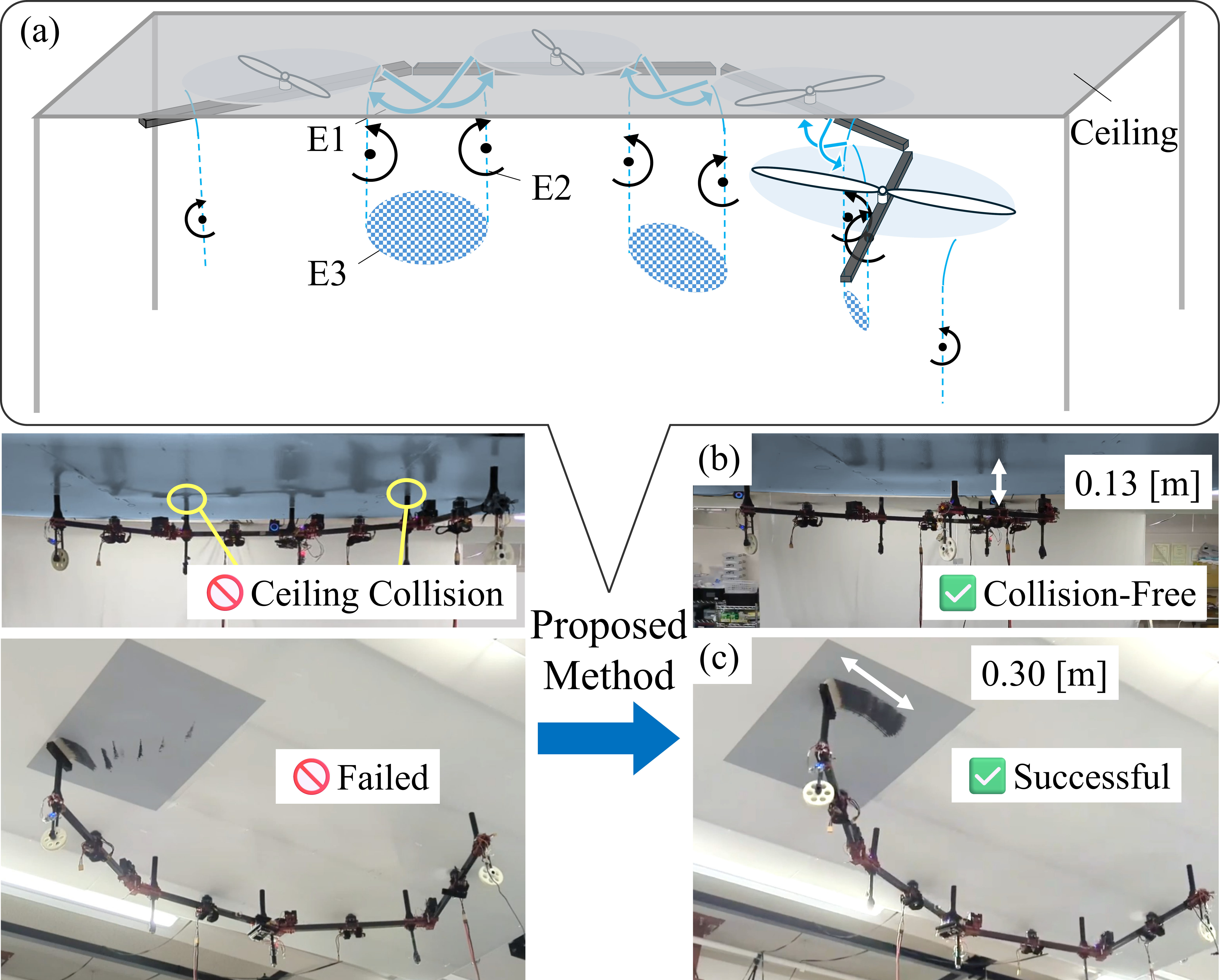}
    \caption{Overview of this study.
    (a) Thrust-ratio model accounting for the ceiling effect and rotor-to-rotor interference represented by (E1)--(E3).    
    (b) Stable flight during deformation while maintaining position tracking at a desired ceiling distance of approximately 0.13~m.
    (c) Continuous painting on a ceiling surface over a distance of approximately 0.30~m.}
    \floatlabelvspace
    \label{fig:fig1}
\end{figure}
Exploiting this deformability near a ceiling would allow the robot to adapt its body configuration to surrounding spatial constraints while maintaining proximity to the ceiling, thereby broadening the range of near-ceiling inspection and manipulation tasks it can perform.
However, maintaining stable flight while deforming near a ceiling is challenging because rotor thrust is affected not only by the ceiling effect \cite{Rossow1985} but also by rotor-to-rotor interference \cite{tokunaga2026,carter2023,sanchez2017}.
In particular, deformation changes the rotor separations in real time, causing more complex variations in thrust characteristics than in conventional multirotors with fixed rotor separations.
Accurately modeling the thrust variation of a rotor requires accounting for its distance from the ceiling and its relative distances and orientations with respect to all other rotors.
Constructing such a model would therefore require thrust measurements over a vast number of combinations of body configurations and near-ceiling conditions, making exhaustive characterization impractical.

In this study, we extend a two-rotor thrust-ratio model that accounts for the ceiling effect and rotor-to-rotor interference to a multirotor system and apply the extended model to a two-dimensional multilinked aerial robot.
Motivated by the stronger rotor-to-rotor interference observed at smaller rotor separations \cite{zhou2017,yoon2016,alvarez2020}, we introduce a nearest-rotor approximation in which only the nearest rotor is considered for each rotor.
Based on this approximation, we construct a multirotor thrust-ratio model using the ceiling distance and nearest-rotor distance of each rotor as inputs (\figref{fig:fig1}(a)).
The resulting model is then used in a feedforward compensation stage downstream of the existing flight controller to adjust the desired rotor thrusts.
The proposed method enabled stable flight during deformation near a ceiling while maintaining position tracking under conditions in which conventional methods could not maintain stable flight (\figref{fig:fig1}(b)).
Furthermore, we demonstrated painting on a ceiling surface as an application of the proposed method (\figref{fig:fig1}(c)).

The key contributions of this work are as follows:
\begin{enumerate}
    \item We extend a two-rotor thrust-ratio model that accounts for the ceiling effect and rotor-to-rotor interference to a multirotor system using a nearest-rotor approximation and develop a feedforward thrust-compensation method based on the extended model.
    \item We demonstrate stable flight during deformation near a ceiling while maintaining position tracking under conditions in which conventional methods resulted in collisions with the ceiling.
    \item We demonstrate the applicability of the proposed method to near-ceiling manipulation through a ceiling-surface painting task, producing a continuous painted line, whereas the ceiling-effect-only method produced gaps.
\end{enumerate}

The remainder of this paper is organized as follows.
Sec.~\ref{sec:related} reviews related work.
Sec.~\ref{sec:model} extends the two-rotor thrust-ratio model to a multirotor system using a nearest-rotor approximation.
Sec.~\ref{sec:control} presents the flight control framework incorporating the proposed thrust compensation.
Sec.~\ref{sec:experiments} experimentally validates the proposed method.
Finally, Sec.~\ref{sec:conclusion} concludes the paper.

%% file: src/related.tex
\section{Related Work}
\label{sec:related}
\subsection{Rotor-to-Rotor Interference and Near-Ceiling Operation of Multilinked Aerial Robots}
In multilinked aerial robots, joint motion changes the relative positions of the rotors distributed across the links.
Consequently, the downwash from an upper rotor may be ingested by a lower rotor, causing rotor-to-rotor interference.
Two approaches have been proposed to address this problem: avoiding rotor-to-rotor interference \cite{zhao_semai_2018,spidar_zhao2025}, and estimating and compensating for interference-induced thrust variations \cite{enhanced_zhao2021}.

Near-ceiling operation of multilinked aerial robots has also been investigated \cite{nishio2020,nishio2024}.
\cite{nishio2020} developed a thrust model accounting for the ceiling effect and applied it to a multilinked aerial robot, achieving stable flight near a ceiling.
\cite{nishio2024} used rotor thrust to press the robot against the ceiling for support, enabling manipulation.
Furthermore, the method in \cite{nishio2024} used motion planning, as in \cite{zhao_semai_2018}, to avoid configurations that cause rotor-to-rotor interference.
However, \cite{nishio2020} considered flight with fixed joint angles, whereas in \cite{nishio2024}, deformation was performed only after the robot had been pressed against and supported by the ceiling.
Therefore, neither study demonstrated stable flight during deformation near a ceiling.
To address this gap, we demonstrate that a multilinked aerial robot can maintain stable flight and position tracking while deforming near a ceiling.

\subsection{Ceiling Effect and Rotor-to-Rotor Interference in Close-Proximity Flight}
The ceiling effect is a phenomenon in which rotor thrust increases as a rotor approaches a ceiling \cite{Rossow1985}.
Compared with flight far from the ceiling, near-ceiling flight is more difficult to control because of changes in thrust characteristics.
Approaches to addressing this effect can be broadly classified into two categories.

The first category comprises online estimation and compensation methods for unknown thrust variations caused by the ceiling effect, including approaches based on NMPC \cite{kocer2019,kocer2018} and adaptive control \cite{outeiro2024}.
In particular, \cite{kocer2019} estimated the thrust variation caused by the ceiling effect online as an external force and incorporated the estimate into NMPC, achieving stable flight near the ceiling without collision.
All of these studies considered multirotors with fixed rotor configurations.

The second category comprises model-based methods that account for thrust variations caused by the ceiling effect using precomputed thrust models.
For a single rotor, models based on momentum theory \cite{Nakanishi2022}, models incorporating blade element theory \cite{hsiao2018,hsiao2019}, and empirical models based on experimental data \cite{franzetti2024} have been proposed. 
In closely spaced multirotor configurations, rotor-to-rotor interference interacts with the ceiling effect, resulting in thrust characteristics different from those caused by the ceiling effect alone \cite{tokunaga2026,sanchez2017,carter2023}. 
Accordingly, thrust models accounting for both the ceiling effect and rotor-to-rotor interference have been proposed \cite{conyers2018,hsiao2019,tokunaga2026}.
The models in \cite{conyers2018,hsiao2019} were developed for multirotors with fixed inter-rotor spacing.
In contrast, \cite{tokunaga2026} considers a two-rotor system consisting of a rotor of interest and the other rotor, and models the thrust ratio as a function of the ceiling distance and inter-rotor spacing. 
However, multilinked aerial robots have three or more rotors distributed across their links, and multiple other rotors are located at different distances from each rotor. 
Moreover, these relative distances change during deformation \cite{zhao2018}. 
Therefore, the model in \cite{tokunaga2026} alone does not specify which inter-rotor distance should be used as the model input for each rotor. 
To address this issue, we introduce a nearest-rotor approximation. For each rotor, the nearest neighboring rotor is selected, and the corresponding inter-rotor distance is used as the input to the two-rotor model. This allows the thrust ratio of each rotor to be computed during deformation.

%% file: src/model.tex
\section{Thrust-Ratio Modeling for Multilinked Aerial Robots Considering Ceiling Effect and Rotor-to-Rotor Interference}
\label{sec:model}
\begin{figure}[t]
    \centering
    \includegraphics[width=0.99\linewidth]{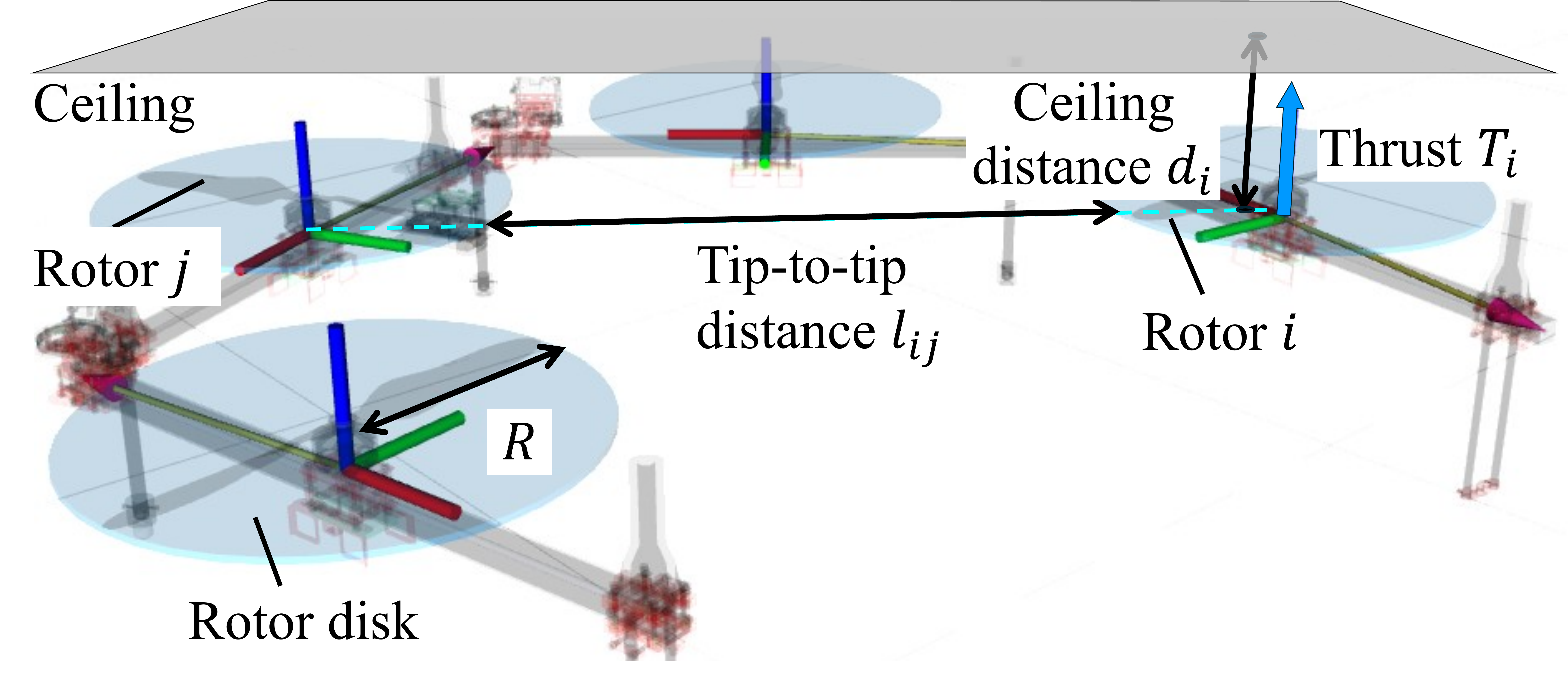}
    \caption{Definitions of the ceiling distance $d_i$, tip-to-tip distance
    $l_{ij}$, rotor thrust $T_i$, and rotor radius $R$ in a multilinked
    aerial robot.}
    \floatlabelvspace
    \label{fig:definition_l_d}
\end{figure}
\begin{figure}[t]
    \centering
    \includegraphics[width=0.99\linewidth]{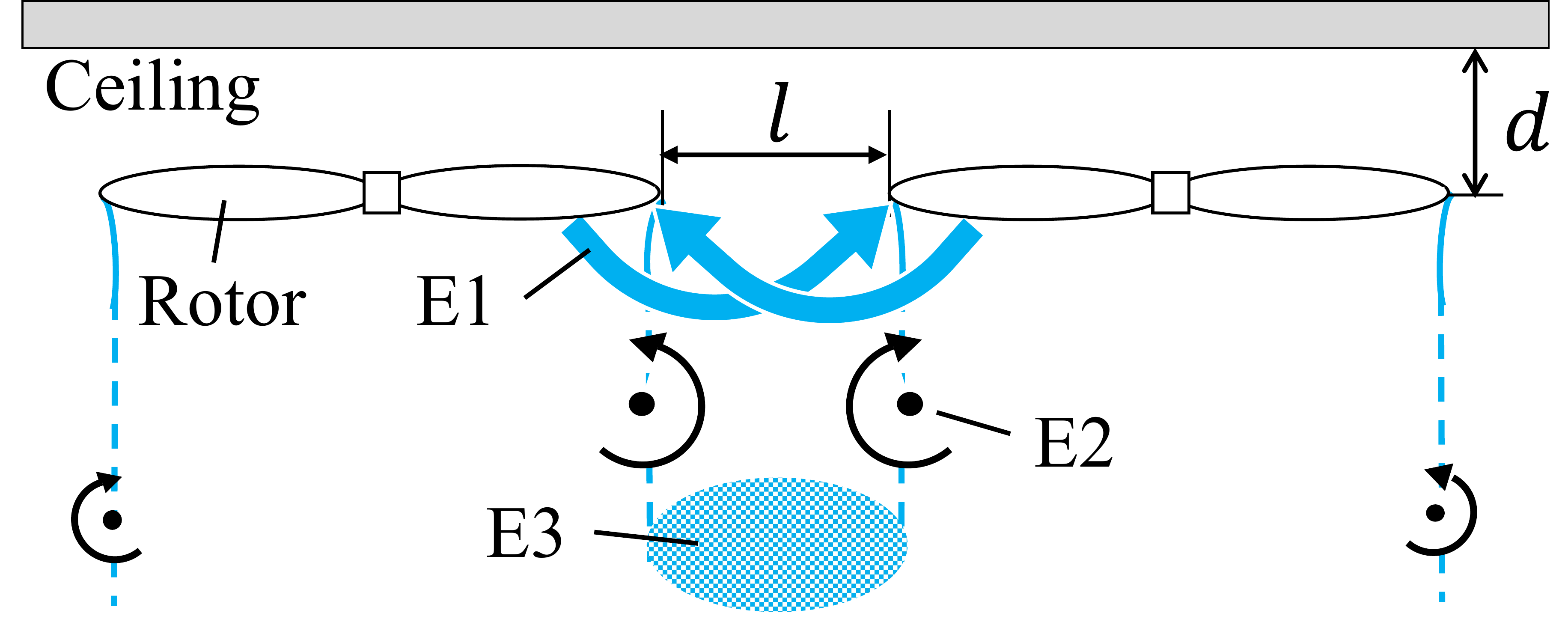}
    \caption{
    Schematic illustration of the two-rotor thrust-ratio model\cite{tokunaga2026}.
    The ceiling distance $d$, tip-to-tip distance $l$, and
    aerodynamic interactions (E1)--(E3) considered in the model
    are shown.
    }
    \floatlabelvspace
    \label{fig:twin}
\end{figure}

This section develops a multirotor thrust-ratio model for multilinked aerial robots representing thrust variations caused by the ceiling effect and rotor-to-rotor interference.
The model is formulated for a two-dimensional multilinked aerial robot, whose rotor axes remain mutually parallel during deformation. 
This scope is adopted to focus on thrust variations arising from the combined ceiling effect and rotor-to-rotor interference without introducing additional angular dependencies associated with rotor-axis inclination.
We further assume sufficiently small roll and pitch angles during near-hover flight, such that the rotor axes remain approximately normal to the ceiling. 
Within this operating regime, the multirotor thrust-ratio model is constructed by combining a nearest-rotor approximation with a two-rotor thrust-ratio model, without modeling variations in relative rotor-axis angles or rotor-to-ceiling angles.
Sec.~\ref{sec:nearest_rotor_approximation} introduces the nearest-rotor approximation. 
Sec.~\ref{sec:two_rotor_model} combines this approximation with the two-rotor thrust-ratio model, and Sec.~\ref{sec:model_identification} describes the experimental identification of the model.

\subsection{Nearest-Rotor Approximation for Thrust Modeling}
\label{sec:nearest_rotor_approximation}
This subsection introduces a nearest-rotor approximation for modeling the thrust variation of each rotor in a multilinked aerial robot.
As shown in \figref{fig:definition_l_d}, $d_i$ denotes the distance from the disk plane of rotor $i$ to the ceiling, and $l_{ij}$ denotes the tip-to-tip distance between the disks of rotors $i$ and $j$. 
These distances are normalized by the rotor radius $R$ as $\bar{d}_i=d_i/R$ and $\bar{l}_{ij}=l_{ij}/R$, respectively.
Let $T_i$ denote the actual thrust generated by rotor $i$ under the current ceiling and rotor-configuration conditions, and let $T_{i,\infty}$ denote the reference thrust generated by the same motor command when the rotor is sufficiently far from both the ceiling and the other rotors.
The thrust ratio is defined as $k_i = T_i / T_{i,\infty}$.
The effects of rotor speed and rotation direction on the thrust coefficient have been reported to be smaller than those of ceiling distance and rotor separation \cite{carter2023,zhou2017}.
We assume constant air density throughout this study.
Under these assumptions, the thrust ratio $k_i$ depends on the ceiling distance $d_i$ and the tip-to-tip distances and relative directions between rotor $i$ and all other rotors $j$, where $j \neq i$.
Motivated by the stronger rotor-to-rotor interference observed at smaller rotor separations \cite{zhou2017,yoon2016,alvarez2020}, we introduce a nearest-rotor approximation in which only the nearest rotor is considered for each rotor.
The normalized nearest-rotor distance for rotor $i$, denoted by $\bar{l}_i^{*}$, is defined as
\begin{equation}
    \bar{l}_i^{\ast}
    =
    \min_{j\neq i}
    \bar{l}_{ij}
    \label{eq:nearest_rotor_distance}
\end{equation}
This approximation allows the thrust variation of rotor $i$ to be modeled using a two-rotor system composed of rotor $i$ and its nearest rotor.
However, this observation does not justify neglecting interference from the other rotors. 
The effect of this approximation is examined experimentally in Sec.~\ref{sec:multi_joint_experiment}.

\subsection{Application of the Two-Rotor Thrust-Ratio Model}
\label{sec:two_rotor_model}
\begin{figure}[t]
    \centering
    \includegraphics[width=0.99\linewidth]{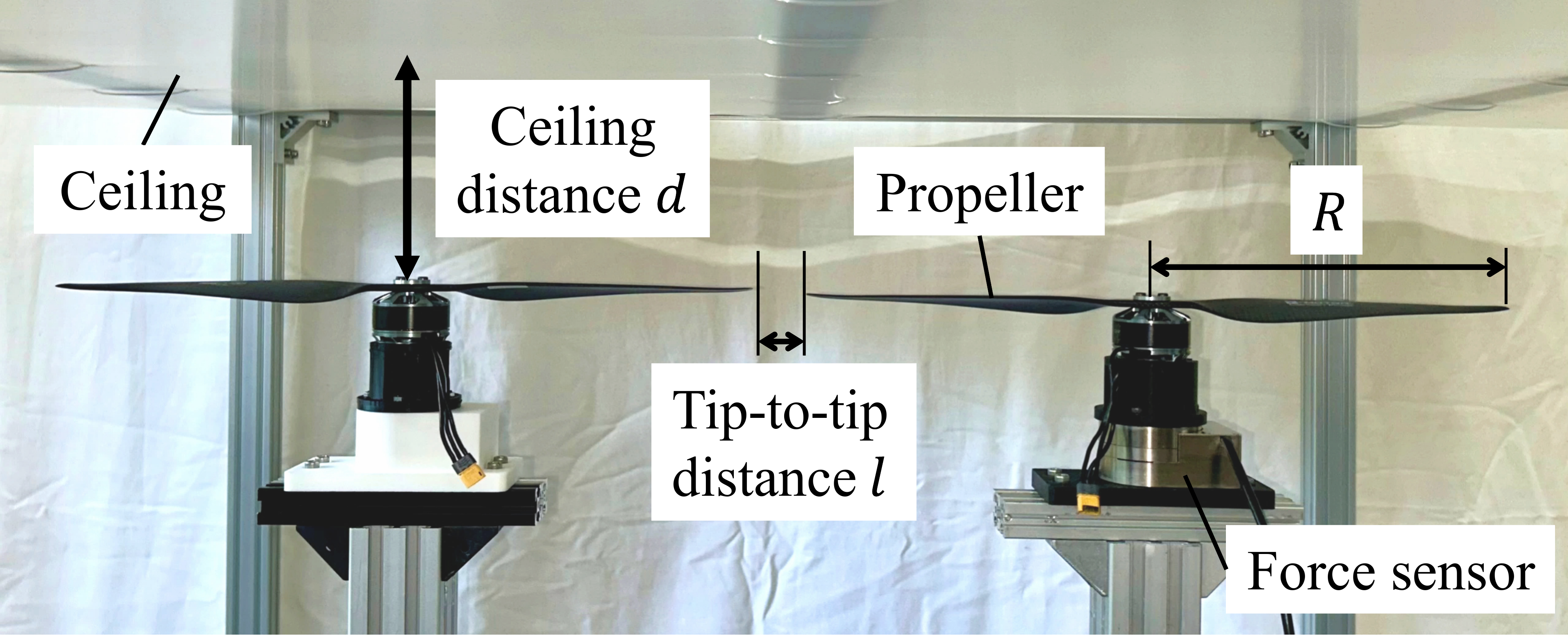}
    \caption{Experimental setup for motor thrust measurement.}
    \floatlabelvspace
    \label{fig:motor_test_setup}
\end{figure}
\begin{table}[!t]
  \centering
  \caption{Tested values of $\bar{d}=d/R$ and $\bar{l}=l/R$; thrust was measured for all combinations.}
  \renewcommand{\arraystretch}{1.3} 
  \begin{tabular}{c|l}
    \hline
    $\bar{d}=d/R$ & 0.3, 0.4, 0.5, 0.7, 1.0, 1.5, 2.0, $\infty$ \\
    $\bar{l}=l/R$ & 0.3, 0.4, 0.5, 0.7, 1.0, 1.5, $\infty$ \\
    \hline
  \end{tabular}
  \floatlabelvspace
  \label{tab:test_conditions}
\end{table}
\begin{figure}[t]
    \centering
    \includegraphics[width=0.99\linewidth]{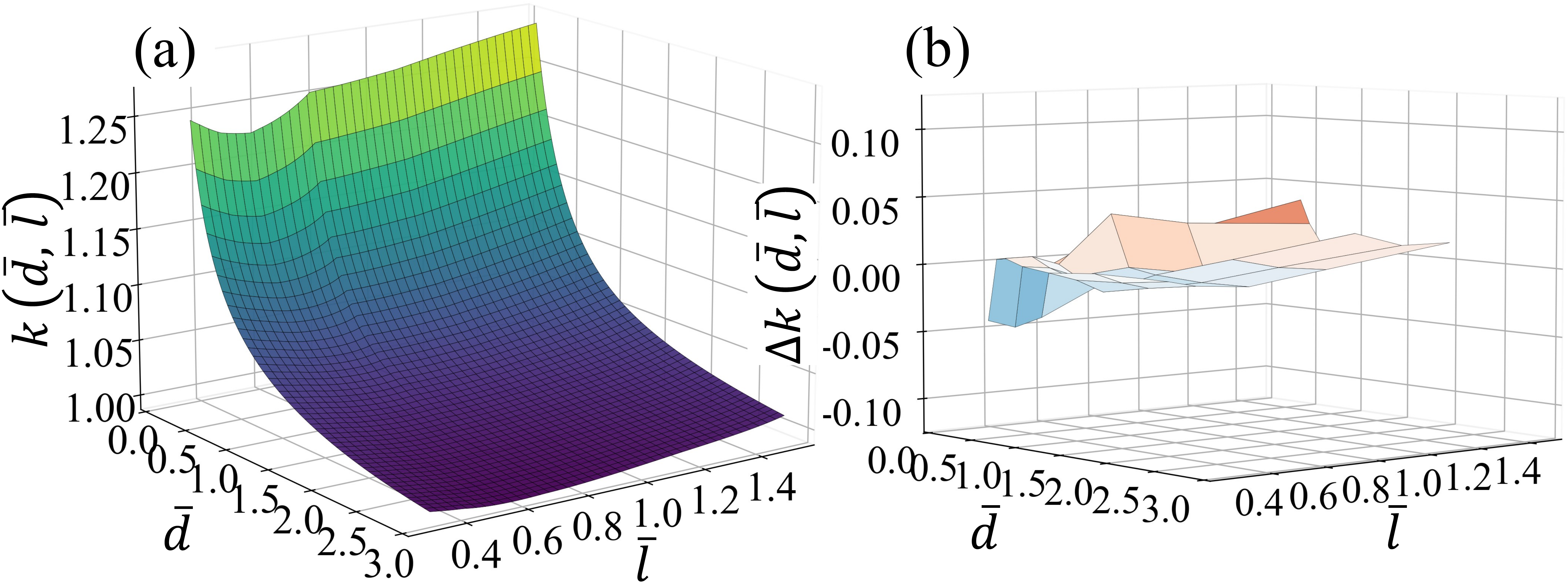}
    \caption{
    (a) Thrust-ratio model $k(\bar{d},\bar{l})$.
    (b) Difference between the predicted and measured thrust ratios,
    $\Delta k = k_{\mathrm{model}} - k_{\mathrm{exp}}$.
    }
    \floatlabelvspace
    \label{fig:motor_test_model}
\end{figure}
The nearest-rotor approximation introduced in Sec.~\ref{sec:nearest_rotor_approximation} allows the thrust variation of each rotor in the multilinked aerial robot to be represented by the two-rotor thrust-ratio model.
In the two-rotor system shown in \figref{fig:twin}, $d$ denotes the distance from the rotor disk plane to the ceiling, and $l$ denotes the tip-to-tip distance between the rotor disks. 
The normalized distances are defined as $\bar{d}=d/R$ and $\bar{l}=l/R$, respectively.
The two-rotor thrust-ratio model $k(\bar{d},\bar{l})$ accounts for the ceiling effect and the three aerodynamic interactions shown in \figref{fig:twin}: (E1) upwash induced by the neighboring rotor, (E2) downwash induced by the wake vortices, and (E3) mutual interference between the wake vortices \cite{tokunaga2026}.
The model does not include variations in relative rotor-axis angles or rotor-to-ceiling angles.
As the ceiling distance increases, the ceiling effect becomes weaker. 
At larger ceiling distances, the thrust ratio predicted by the model decreases as the inter-rotor spacing decreases.
Further details of the model are provided in \cite{tokunaga2026}.
When this model is applied to rotor $i$ with the normalized ceiling distance $\bar{d}_i$ and normalized nearest-rotor distance $\bar{l}_i^{\ast}$ as inputs, its thrust ratio is approximated by
\begin{equation}
  k_i
  \simeq
  k
  \left(
    \bar{d}_i,
    \bar{l}_i^{\ast}
  \right)
  \label{eq:nearest_thrust_ratio_model}
\end{equation}

\subsection{Experimental Identification of the Two-Rotor Thrust-Ratio Model}
\label{sec:model_identification}
To identify the two-rotor thrust-ratio model $k(\bar{d},\bar{l})$, we conducted thrust measurements using the experimental setup shown in \figref{fig:motor_test_setup}.
We used CF-Prop propellers with a diameter of $D=381~\mathrm{mm}$ and MN-3510-25 KV350 motors (T-MOTOR).
A force sensor (PFS055YA501U6, Leptrino; measurement range: $\pm 500~\mathrm{N}$) was used to measure thrust at a sampling rate of $100~\mathrm{Hz}$.
Measurements were conducted for all combinations of the normalized ceiling distances $\bar{d}$ and normalized tip-to-tip distances $\bar{l}$ listed in Table~\ref{tab:test_conditions}.
Because the effects of rotor speed and rotation direction on the thrust coefficient have been reported to be smaller than those of ceiling distance and rotor separation\cite{carter2023,zhou2017}, the two propellers were configured to rotate in opposite directions (CW/CCW), and the input pulse width to each ESC was fixed at $1600~\mu\mathrm{s}$ throughout the measurements.
During the measurements, the motors were supplied with 25.2 V from a regulated power supply.
Sufficiently short and thick cables were used to ensure that voltage drop was negligible, so no voltage compensation was applied. Closed-loop rotor-speed control was not used.
For each condition, thrust was measured 10 times, and the mean thrust was used for analysis.
The temporal standard deviation of thrust was also calculated over the steady-state interval of each measurement. 
The tendency for thrust fluctuations to increase as the inter-rotor spacing decreased, as previously reported in the absence of a ceiling \cite{zhou2017}, was also observed under many near-ceiling conditions. 
In contrast, the thrust fluctuations did not vary monotonically with ceiling distance.

Using the measured thrust ratios, we identified the parameters of the two-rotor thrust-ratio model $k(\bar{d},\bar{l})$ proposed in \cite{tokunaga2026}.
\figref{fig:motor_test_model} shows (a) the identified model and (b) the difference between the predicted and measured thrust ratios.
The RMSE between the predicted and measured thrust ratios was 0.016.
Although the ceiling and inter-rotor distances are normalized by the rotor radius $R$, the model has been experimentally validated at only one rotor scale; its applicability to substantially different rotor sizes remains untested.

%% file: src/control.tex
\section{Flight Control Framework Incorporating the Proposed Thrust Compensation}
\label{sec:control}
\begin{figure}[t]
    \centering
    \includegraphics[width=0.99\linewidth]{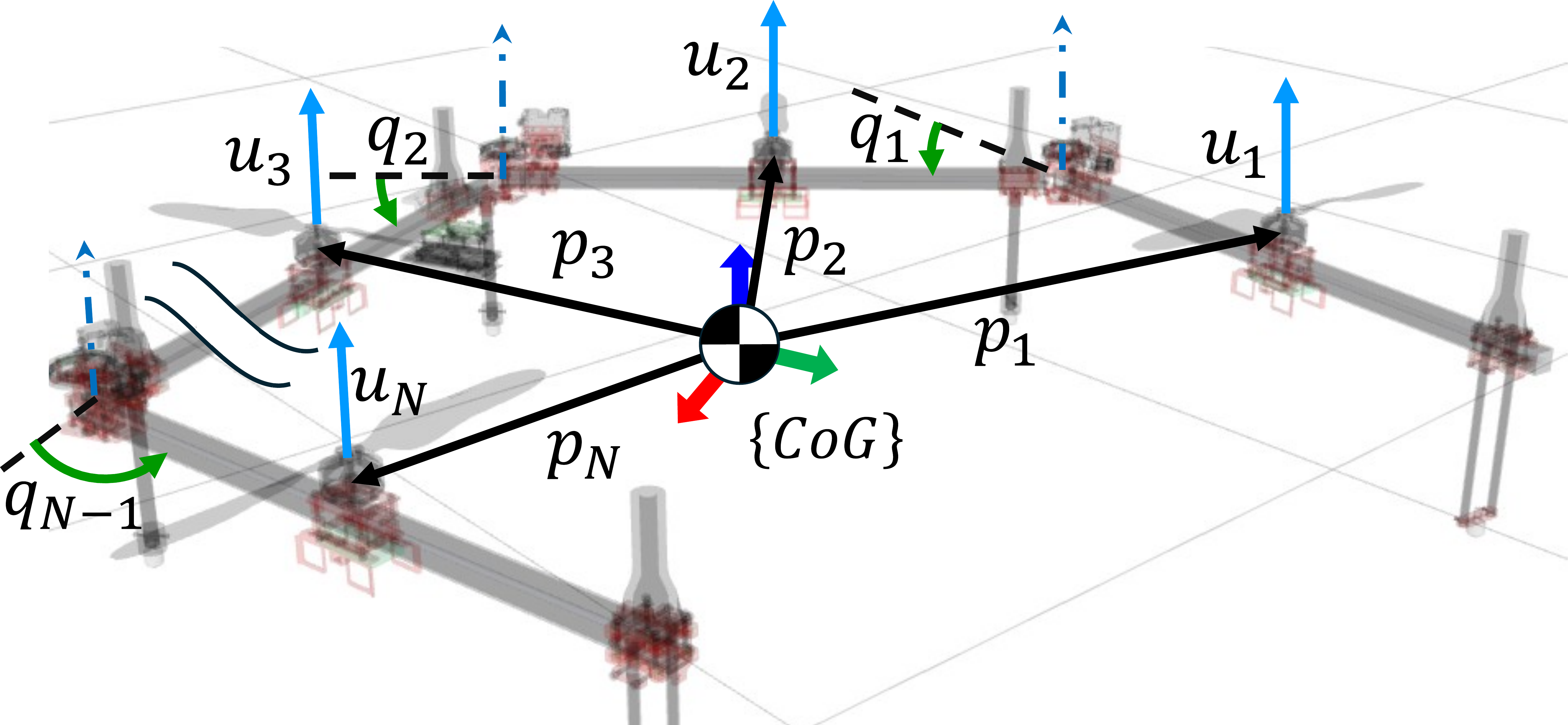}
    \caption{Kinematic model of the multilinked aerial robot. }
    \floatlabelvspace
    \label{fig:kinematics_model}
\end{figure}
\begin{figure}[t]
    \centering
    \includegraphics[width=0.99\linewidth]{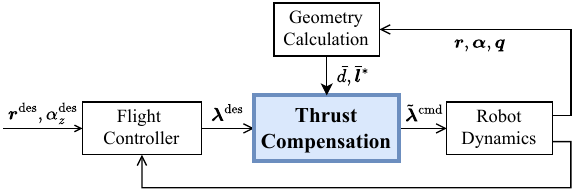}
    \caption{Flight control framework incorporating the proposed thrust compensation for the multilinked aerial robot.}
    \floatlabelvspace
    \label{fig:control_framework}
\end{figure}

This section presents a flight control framework that incorporates the proposed thrust-compensation method based on the thrust-ratio model developed in Sec.~\ref{sec:model}.
Sec.~\ref{sec:approximate_dynamics} describes the approximate dynamics of the multilinked aerial robot, and Sec.~\ref{sec:thrust_compensation} presents the proposed method and its integration into the existing flight controller.
\subsection{Approximate Dynamics of the Multilinked Aerial Robot}
\label{sec:approximate_dynamics}

We assume that the joint angular velocities are sufficiently small and that the entire multilinked robot behaves as a single rigid body at each time instant.
Neglecting the dynamic effects caused by relative motion among the links, the approximate dynamics of the robot are given by
\begin{gather}
m_{\Sigma}
\left(
\ddot{\boldsymbol{r}}
+
\boldsymbol{g}
\right)
=
\boldsymbol{C}
\boldsymbol{f}
\label{eq:translational_dynamics}
\\
I_{\Sigma}(\boldsymbol{q})
\ddot{\boldsymbol{\alpha}}
+
\boldsymbol{\omega}
\times
I_{\Sigma}(\boldsymbol{q})
\boldsymbol{\omega}
=
\boldsymbol{\tau}
\label{eq:rotational_dynamics}
\end{gather}
Here, $\boldsymbol{q}=[q_1,\ldots,q_{N-1}]^{\mathsf{T}}\in\mathbb{R}^{N-1}$ is the joint-angle vector defined in \figref{fig:kinematics_model}, and $m_{\Sigma}$ and $I_{\Sigma}(\boldsymbol{q})$ denote the total mass and inertia tensor of the multilinked robot, respectively.
Each $q_i$ represents the relative joint angle between two adjacent links. 
The rotation axes of all joints are mutually parallel, and the robot therefore deforms within a plane through joint motion.
The vector $\boldsymbol{r}$ denotes the position of the $\{CoG\}$ frame expressed in the world frame, while $\boldsymbol{\alpha}$ and $\boldsymbol{\omega}$ denote its orientation represented by ZYX Euler angles and the robot angular velocity expressed in the $\{CoG\}$ frame, respectively.
The matrix $\boldsymbol{C}$ transforms vectors from the $\{CoG\}$ frame to the world frame.
The vector $\boldsymbol{g}=[0,\,0,\,g]^{\mathsf{T}}$ is expressed in the world frame, where $g$ denotes the gravitational acceleration magnitude.
Because the robot operates near hover, we assume that $\dot{\boldsymbol{\alpha}}\approx\boldsymbol{\omega}$.

Let $\lambda_i$ and $\boldsymbol{u}_i$ be the thrust magnitude and thrust direction of rotor $i$, respectively.
Since all rotor thrusts are directed along the $z$-axis of the $\{CoG\}$ frame, $\boldsymbol{u}_i=\boldsymbol{e}_z$, where $\boldsymbol{e}_z=[0,\,0,\,1]^{\mathsf{T}}$.
Thus, the resultant force $\boldsymbol{f}$ and the resultant moment $\boldsymbol{\tau}$ about the CoG due to the rotor thrusts are expressed as
\begin{equation}
\begin{aligned}
\begin{bmatrix}
\boldsymbol{f} \\
\boldsymbol{\tau}
\end{bmatrix}
&=
\sum_{i=1}^{N}
\begin{bmatrix}
\lambda_i \boldsymbol{e}_z \\
\lambda_i
\left(
\boldsymbol{p}_i
\times
\boldsymbol{e}_z
+
\kappa_i \boldsymbol{e}_z
\right)
\end{bmatrix}
=
\begin{bmatrix}
\boldsymbol{O}_{2\times N} \\
\tilde{Q}(\boldsymbol{q})
\end{bmatrix}
\boldsymbol{\lambda}
\end{aligned}
\label{eq:wrench_allocation}
\end{equation}
Here, $\boldsymbol{\lambda}=[\lambda_1,\ldots,\lambda_N]^{\mathsf{T}}\in\mathbb{R}^{N}$, $\boldsymbol{p}_i$, $\kappa_i$, and $\tilde{\boldsymbol{Q}}(\boldsymbol{q})$ denote the vector of rotor thrust magnitudes, the position vector of rotor $i$ expressed in the $\{CoG\}$ frame, the coefficient relating the thrust of rotor $i$ to its rotor drag moment, and the configuration-dependent
thrust-allocation matrix, respectively.

\subsection{Thrust Compensation Based on the Proposed Model}
\label{sec:thrust_compensation}
The flight control framework incorporating the proposed thrust compensation is shown in \figref{fig:control_framework}.
Here, $\boldsymbol{r}^{\mathrm{des}}$ and $\alpha_z^{\mathrm{des}}$ denote the desired position and desired yaw angle, respectively.
Let $\boldsymbol{\lambda}^{\mathrm{des}}=[\lambda^{\mathrm{des}}_1,\ldots,\lambda^{\mathrm{des}}_N]^\mathrm{T}\in \mathbb{R}^{N}$ denote the desired rotor-thrust vector generated by the existing flight controller.
In the thrust compensation block shown in \figref{fig:control_framework}, the desired rotor-thrust vector $\boldsymbol{\lambda}^{\mathrm{des}}$ is adjusted based on the thrust-ratio model developed in Sec.~\ref{sec:model}.
The normalized nearest-rotor distance vector used for thrust compensation, $\bar{\boldsymbol{l}}^{\ast}=[\bar{l}_1^{\ast},\ldots,\bar{l}_N^{\ast}]^{\mathsf{T}}\in\mathbb{R}^{N}$, is computed from the joint angles $\boldsymbol{q}$ using the robot's kinematic model.

We further assume that the roll and pitch angles remain sufficiently small during flight.
Under this assumption, the centers of all rotor disks have approximately the same z-coordinate in the world frame.
Therefore, the ceiling distances of all rotors are assumed to be equal, and a common normalized ceiling distance $\bar{d}$ is used for all rotors.
The distance between the center of Rotor~1's disk and the ceiling is calculated from the robot position $\boldsymbol{r}$, orientation $\boldsymbol{\alpha}$, known robot geometry, and ceiling position. 
The common normalized ceiling distance $\bar{d}$ is obtained by normalizing this distance by the rotor radius $R$.

The resulting $\bar{d}$ and $\bar{l}_i^{\ast}$ are used as inputs to the thrust-ratio model $k(\bar{d},\bar{l})$ to compute the thrust ratio of each rotor as $k_i=k(\bar{d},\bar{l}_i^{\ast})$.
Using these thrust ratios, the compensated thrust-command vector $\tilde{\boldsymbol{\lambda}}^{\mathrm{cmd}}$ is given by
\begin{equation}
\tilde{\boldsymbol{\lambda}}^{\mathrm{cmd}}
=
\operatorname{diag}\left(k_1^{-1},\ldots,k_N^{-1}\right)
\boldsymbol{\lambda}^{\mathrm{des}}
\label{eq:thrust_compensation}
\end{equation}

The proposed compensation is implemented as a model-based feedforward stage downstream of the existing flight controller.
This arrangement allows the compensation to be incorporated without modifying the existing flight controller.
The thrust ratios used for compensation are computed in real time from the identified thrust-ratio model using the current ceiling and nearest-rotor distances.

%% file: src/experiment.tex
\section{EXPERIMENTS}
In this section, we validate the proposed method using the multilinked aerial robot described in Sec.~\ref{sec:robot_platform}.
The following three experiments were conducted:
\begin{enumerate}
    \item Comparison with other methods during deformation of a single joint
    (Sec.~\ref{sec:single_joint_experiment})
    \item Demonstration of stable flight during simultaneous deformation of all joints
    (Sec.~\ref{sec:multi_joint_experiment})
    \item Demonstration of near-ceiling manipulation through ceiling-surface painting
    (Sec.~\ref{sec:painting_experiment})
\end{enumerate}

In the following deformation-flight experiments, $d^{\mathrm{des}}$ denotes the desired common ceiling distance corresponding to the desired altitude $r_z^{\mathrm{des}}$, and its normalized value is defined as $\bar{d}^{\mathrm{des}}=d^{\mathrm{des}}/R$.
\label{sec:experiments}

\subsection{Robot Platform}
\label{sec:robot_platform}
\begin{figure}[t]
    \centering
    \includegraphics[width=0.99\linewidth]{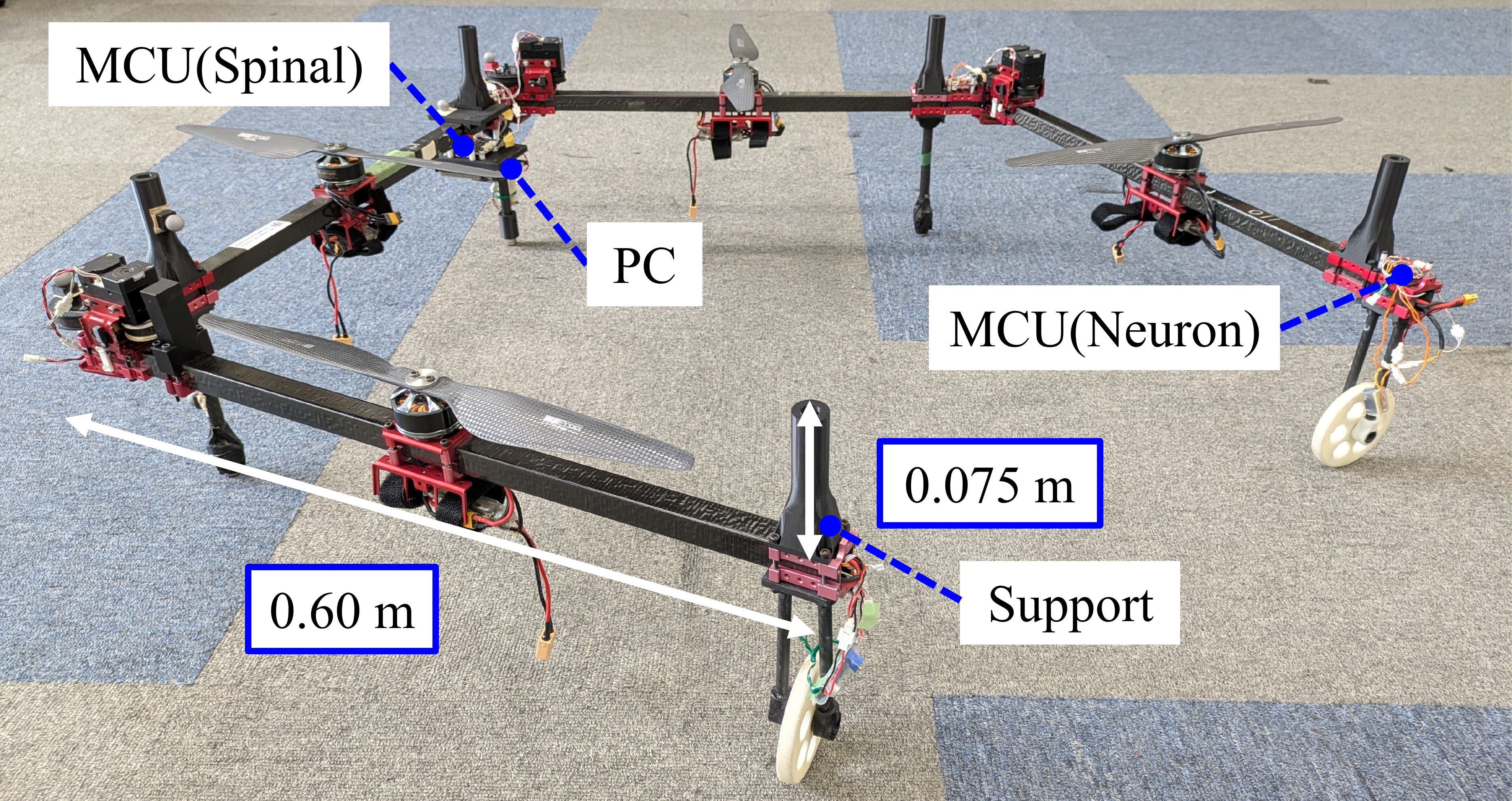}
    \caption{Overview of the multilinked aerial robot~\cite{zhao2018}.}
    \floatlabelvspace
    \label{fig:hydrus_hard}
\end{figure}
The overall hardware configuration of the two-dimensional multilinked aerial robot~\cite{zhao2018} used in the experiments is shown in \figref{fig:hydrus_hard}.
For the four-link robot used in the experiments, $N=4$ and $\boldsymbol{q}=[q_1,q_2,q_3]^\mathrm{T}$, as defined in \figref{fig:kinematics_model}.
Each rotor has a radius of $R=0.1905~\mathrm{m}$.
To prevent the propellers from directly contacting the ceiling in the event of a collision, protective supports are installed at several locations on the robot.
The onboard computer is a Khadas VIM4 (quad-core Arm Cortex-A73, 2.2~GHz; quad-core Arm
Cortex-A53, 2.0~GHz).
The robot state is estimated using an IMU and a motion-capture system.
The Spinal board communicates with the Neuron boards distributed across the links through the internal communication system to control the servo motors and rotor ESCs on each link \cite{anzai2017}.
The existing flight controller\cite{zhao2018} consists of a horizontal-position PID controller and an LQI controller for altitude and attitude.
The PID controller generates the desired roll and pitch angles from the horizontal position errors, while the LQI controller computes the desired rotor-thrust vector $\boldsymbol{\lambda}^{\mathrm{des}}$.
The thrust ratio of each rotor is updated at 40~Hz on the onboard computer.
The updated thrust ratios are transmitted to the real-time attitude-control board, where the compensated thrust commands are calculated at 500~Hz according to \eqref{eq:thrust_compensation}.
During the flight experiments, the motors were supplied with 25.2~V from a regulated power supply. To achieve the desired rotor thrusts, PWM commands were calculated from the compensated thrust commands based on the supply voltage measured by an onboard voltage sensor, using feedforward voltage compensation instead of closed-loop rotor-speed control.
Further details of the mechanical configuration and control system of the two-dimensional multilinked aerial robot can be found in \cite{zhao2018}.

\subsection{Comparison of Thrust Compensation Methods During Single-Joint Deformation}
\label{sec:single_joint_experiment}
\subsubsection{Experimental Conditions}
To evaluate the effectiveness of the proposed method, we compared the following three methods:
\begin{enumerate}
\renewcommand{\labelenumi}{(\roman{enumi})}
  \item No compensation
  \item Ceiling-effect-only compensation
  \item Proposed compensation
\end{enumerate}
In method (i), the thrust ratios of all rotors in \eqref{eq:thrust_compensation} were set to $k_i=1$, resulting in $\boldsymbol{\tilde{\lambda}}^{\mathrm{cmd}}=\boldsymbol{\lambda}^{\mathrm{des}}$.
In method (ii), rotor-to-rotor interference was neglected by setting $\bar{l}_i^{*}=\infty$ and using $k_i=k(\bar{d},\infty)$.
In method (iii), the thrust ratio of each rotor was calculated as $k_i=k(\bar{d},\bar{l}_i^{*})$ using its normalized nearest-rotor distance $\bar{l}_i^{*}$.
To compare the three methods under identical conditions, $q_1$ and $q_2$ were fixed at $1.40~\mathrm{rad}$ and $0.60~\mathrm{rad}$, respectively, and only $q_3$ was varied from $1.40~\mathrm{rad}$ to $0.60~\mathrm{rad}$.
The experiments were conducted at $\bar{d}^{\mathrm{des}}=0.7$, $0.8$, and $1.0$.
Each combination of compensation method and desired ceiling distance was evaluated in a single trial.

\subsubsection{Experimental Results}

\begin{figure}[t]
    \centering
    \includegraphics[width=0.99\linewidth]{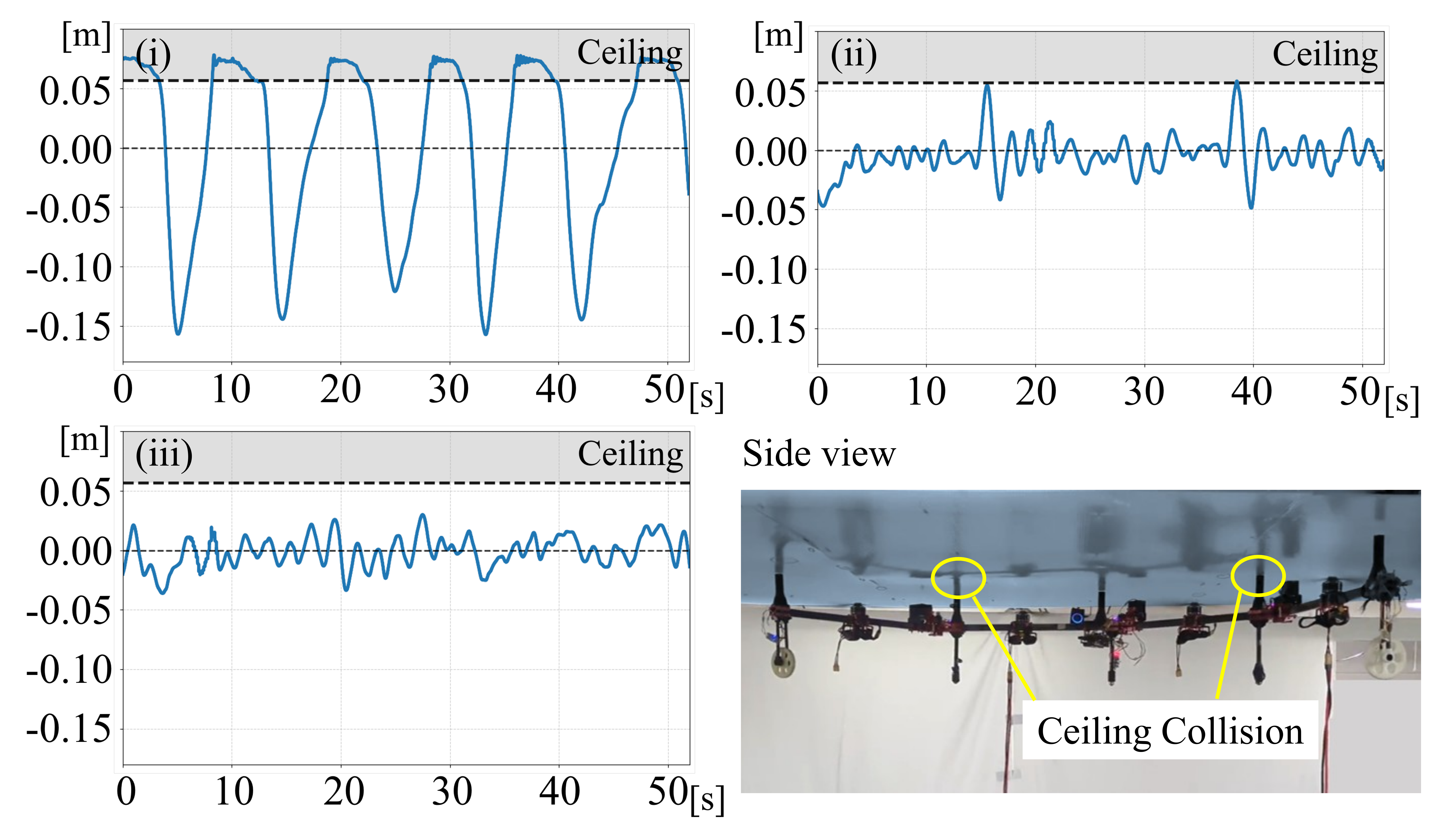}
    \caption{(i)--(iii): Altitude tracking errors for methods (i)--(iii), respectively, at $\bar{d}^{\mathrm{des}}=0.7$.
    The thick horizontal dashed line denotes the threshold at which the protective supports collide with the ceiling, and the gray-shaded region indicates the ceiling-collision region.
    Side view: Image of the robot at the moment of ceiling collision.
    }
  \floatlabelvspace
  \label{fig:cog_position_error_0R7}
\end{figure}

\tabref{tab:comparison_results} summarizes the maximum absolute altitude tracking error $\max |e_z|$, its RMSE, and the RMSE of the horizontal position tracking error during deformation.
\figref{fig:cog_position_error_0R7} shows the altitude tracking errors for methods (i)--(iii) at $\bar d^{des}=0.7$, together with a side view at ceiling collision.

\newcommand{\result}[1]{%
  \makebox[2.5em][c]{#1}%
}
\newcommand{\controllerhead}[1]{\makebox[6.2em][c]{#1}}
\newcommand{\rmsehead}[1]{\makebox[5.0em][c]{#1}}
\newcommand{\resultrowstrut}{\rule{0pt}{2.0ex}}
\begin{table}[t]
  \centering
  \caption{
    Position tracking error metrics for the three methods during single-joint deformation.
    For conditions in which the robot collided with the ceiling, the error metrics were not calculated, and the corresponding entries are denoted by ``--''.
    Bold values indicate the smallest value of each error metric among the collision-free methods for each $\bar{d}^{\mathrm{des}}$.
  }
  \label{tab:comparison_results}
  \small
  \setlength{\tabcolsep}{2.5pt}
  \renewcommand{\arraystretch}{1.2}
  \begin{tabular}{c c|c c c}
    \hline
    $\bar{d}^{\mathrm{des}}$ &
    Method &
    \shortstack{$\max |e_z|$ [m]} &
    \shortstack{$\mathrm{RMSE}_{z}$ [m]} &
    \shortstack{$\mathrm{RMSE}_{xy}$ [m]} \\
    \hline
    \multirow{3}{*}{0.7}
    & (i)   & -- & -- & -- \\
    & (ii)  & -- & -- & -- \\
    & (iii)
    & $\mathbf{3.62{\times}10^{-2}}$
    & $\mathbf{1.29{\times}10^{-2}}$
    & $\mathbf{6.52{\times}10^{-2}}$ \\
    \hline
    \multirow{3}{*}{0.8}
    & (i)   & -- & -- & -- \\
    & (ii)
    & $3.37{\times}10^{-2}$
    & $1.28{\times}10^{-2}$
    & $7.50{\times}10^{-2}$ \\
    & (iii)
    & $\mathbf{2.99{\times}10^{-2}}$
    & $\mathbf{1.15{\times}10^{-2}}$
    & $\mathbf{6.49{\times}10^{-2}}$ \\
    \hline
    \multirow{3}{*}{1.0}
    & (i)
    & $4.40{\times}10^{-2}$
    & $1.41{\times}10^{-2}$
    & $7.29{\times}10^{-2}$ \\
    & (ii)
    & $\mathbf{3.20{\times}10^{-2}}$
    & $1.09{\times}10^{-2}$
    & $6.49{\times}10^{-2}$ \\
    & (iii)
    & $3.39{\times}10^{-2}$
    & $\mathbf{9.82{\times}10^{-3}}$
    & $\mathbf{5.81{\times}10^{-2}}$ \\
    \hline
  \end{tabular}
\end{table}

We first compare the smallest desired ceiling distance at which each method maintained collision-free flight during deformation.
At $\bar{d}^{\mathrm{des}}=1.0$, no ceiling collision occurred with any of the three methods.
At $\bar{d}^{\mathrm{des}}=0.8$, the robot collided with the ceiling under method (i), whereas methods (ii) and (iii) maintained collision-free flight during deformation.
At the smallest desired ceiling distance, $\bar{d}^{\mathrm{des}}=0.7$, the robot collided with the ceiling under methods (i) and (ii), whereas only method (iii) maintained collision-free flight.
As shown in \figref{fig:cog_position_error_0R7}, method (i) exhibited a substantial deterioration in altitude tracking, and the robot collided with the ceiling multiple times during joint motion.
Method (ii) reduced the altitude tracking error relative to method (i); however, the robot still collided with the ceiling twice.
In contrast, no ceiling collision occurred under method (iii).
These results demonstrate that the proposed method (iii) enables stable flight during deformation at smaller ceiling distances than the no-compensation method (i) and the ceiling-effect-only method (ii).

We next examine the position tracking accuracy during deformation.
At $\bar{d}^{\mathrm{des}}=0.8$, method (iii) yielded smaller values of $\max |e_z|$, $\mathrm{RMSE}_z$, and $\mathrm{RMSE}_{xy}$ than method (ii).
At $\bar{d}^{\mathrm{des}}=1.0$, method (ii) achieved the smallest $\max |e_z|$, whereas method (iii) achieved the smallest $\mathrm{RMSE}_z$ and $\mathrm{RMSE}_{xy}$.
Overall, in the conducted trials, the proposed method not only enabled stable flight during deformation at a smaller ceiling distance than the conventional methods but also improved position tracking accuracy.

\begin{figure}[t]
    \centering
    \includegraphics[width=0.99\linewidth]{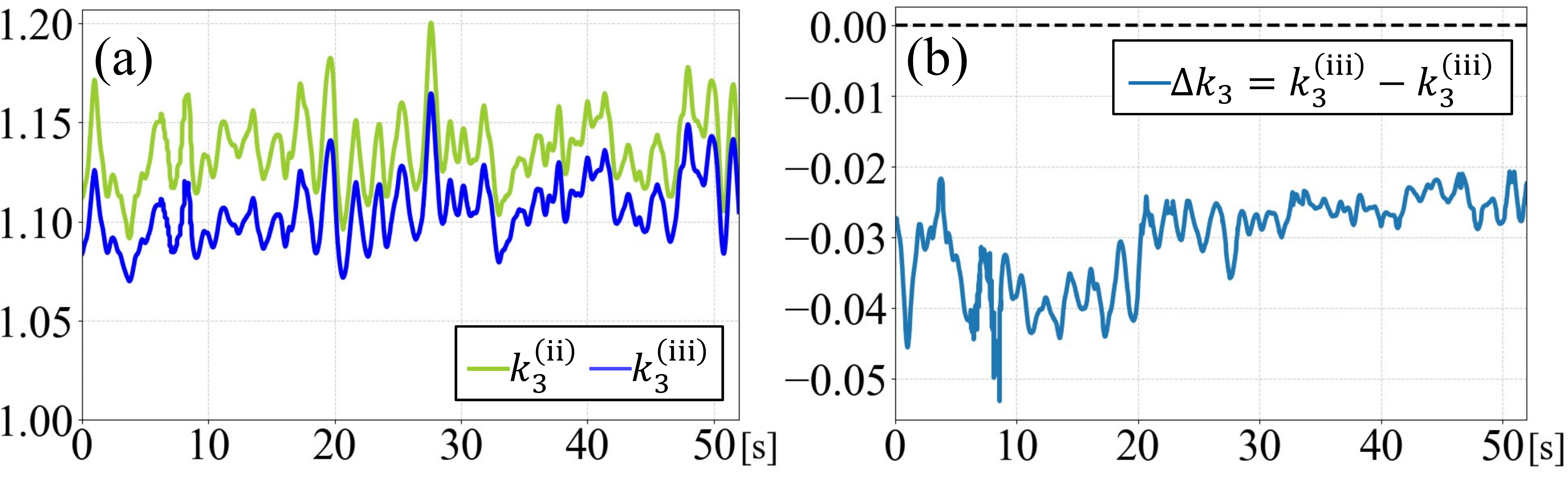}
    \caption{\
    Thrust-ratio variation of Rotor~3 during deformation at $\bar{d}^{\mathrm{des}}=0.7$.
    (a) Thrust ratios calculated using the ceiling-effect-only method, $k_3^{\mathrm{(ii)}}$, and the proposed method, $k_3^{\mathrm{(iii)}}$.
    (b) Their difference, defined as $\Delta k_3 = k_3^{\mathrm{(iii)}} - k_3^{\mathrm{(ii)}}$.
    }
    \floatlabelvspace
    \label{fig:k_comparison}
\end{figure}
\begin{figure*}[t]
    \centering
    \includegraphics[width=0.99\linewidth]{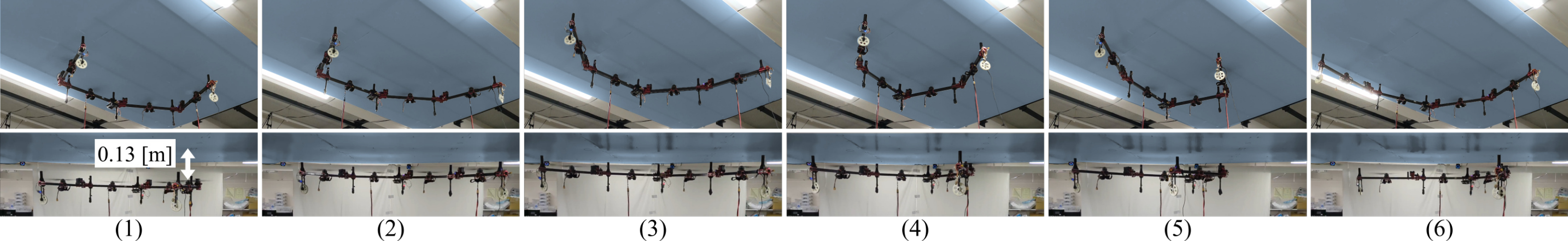}
    \caption{
    Snapshots of the robot during deformation.
    The top and bottom rows show oblique and side views, respectively.
    The ceiling surface is indicated in blue.
    Each column corresponds to (1)--(6) in \figref{fig:dynamic_motion_q_def}.
    Stable flight during deformation was achieved at a desired ceiling distance of approximately $0.13~\mathrm{m}$.
    }
    \floatlabelvspace
    \label{fig:dynamic_motion}
\end{figure*}
\begin{figure}[!t]
    \centering
    \includegraphics[width=0.99\linewidth]{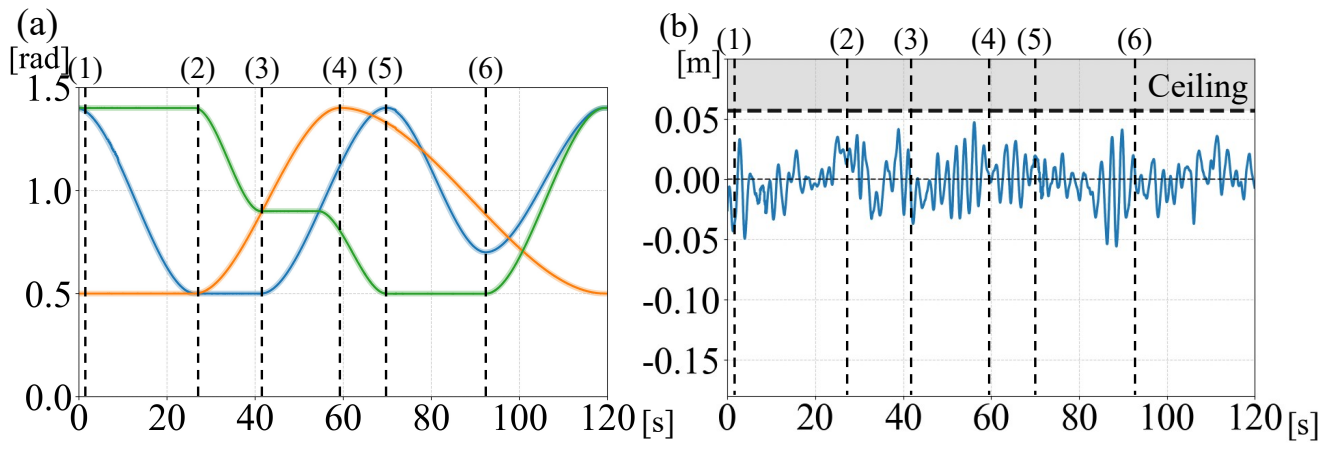}
    \caption{
    (a) Reference and measured joint trajectories.
    (b) Altitude tracking error.
    The thick horizontal dashed line denotes the threshold at which the protective supports collide with the ceiling, and the gray-shaded region indicates the ceiling-collision region.
    }
    \floatlabelvspace
    \label{fig:dynamic_motion_q_def}
\end{figure}
\subsubsection{Discussion}

This subsection examines why the proposed method achieved stable flight during deformation closer to the ceiling and improved position tracking accuracy compared with the ceiling-effect-only method.
We focus on $\bar{d}^{\mathrm{des}}=0.7$, where only the proposed method maintained stable flight during deformation.
Since $k_3$ and $k_4$ were identical throughout deformation and exhibited larger variations than $k_1$ and $k_2$, we use $k_3$ to represent the thrust-ratio variation during deformation.
For comparison, $k_3^{(\mathrm{ii})}$ for the ceiling-effect-only method was calculated offline using the ceiling distance and joint angles at each time step in the same experimental log.
\figref{fig:k_comparison}(a) compares $k_3^{\mathrm{(ii)}}$ and $k_3^{\mathrm{(iii)}}$, and \figref{fig:k_comparison}(b) shows their difference $\Delta k_3$.
\figref{fig:k_comparison} shows that the ceiling-effect-only method predicted a larger thrust ratio than the proposed method because it neglected rotor-to-rotor interference.
Compared with $k_3^{(\mathrm{ii})}$, $k_3^{(\mathrm{iii})}$ was smaller by 2.68\% on average and by up to 4.62\%.
The smaller predicted thrust ratio likely led to more appropriate thrust commands, thereby improving position tracking accuracy and enabling stable flight during deformation at a smaller ceiling distance.

\subsection{Stable Flight During Simultaneous Deformation of All Joints}
\label{sec:multi_joint_experiment}

\subsubsection{Experimental Conditions}
In this experiment, we simultaneously varied all three joint angles, $q_1$, $q_2$, and $q_3$, to evaluate the applicability of the proposed method to simultaneous deformation of all joints.
The reference trajectories of the three joint angles are shown in \figref{fig:dynamic_motion_q_def}(a).
The experiment was conducted at $\bar{d}^{\mathrm{des}}=0.7$, a condition under which neither conventional method maintained collision-free flight in Sec.~\ref{sec:single_joint_experiment}.

\subsubsection{Experimental Results}

\figref{fig:dynamic_motion_q_def} shows (a) the reference and measured joint trajectories and (b) the altitude tracking error.
\figref{fig:dynamic_motion} shows oblique and side views at the time instants labeled (1)--(6) in \figref{fig:dynamic_motion_q_def}.
As shown in Sec.~\ref{sec:single_joint_experiment}, even during single-joint deformation, the robot collided with the ceiling under both conventional methods at $\bar{d}^{\mathrm{des}}=0.7$ (a desired ceiling distance of approximately $0.13~\mathrm{m}$).
In contrast, the proposed method maintained collision-free flight at the same desired ceiling distance even when all three joints were varied simultaneously.
During deformation, the maximum absolute altitude tracking error, $\max |e_z|$, was $5.58\times10^{-2}~\mathrm{m}$, and the RMSEs of the altitude and horizontal position tracking errors were $1.75\times10^{-2}~\mathrm{m}$ and $9.35\times10^{-2}~\mathrm{m}$, respectively.
These results demonstrate that the proposed method can maintain stable flight and position tracking not only during single-joint deformation but also during simultaneous deformation of all three joints.

\subsubsection{Discussion}
\begin{figure}[t]
    \centering
    \includegraphics[width=0.99\linewidth]{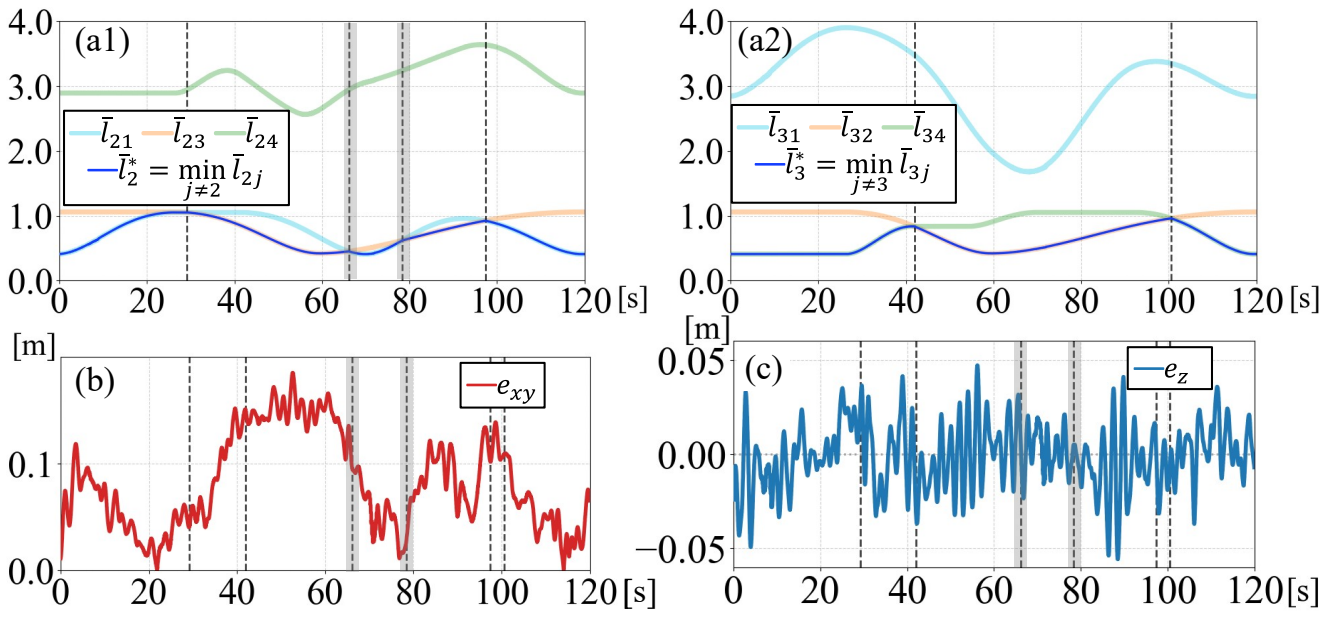}
    \caption{
      (a1), (a2): Normalized tip-to-tip distances from Rotor~2 and Rotor~3, respectively, to the other rotors, together with their minimum values.
      (b), (c): Horizontal and altitude tracking errors $e_{xy}$ and $e_z$, respectively.
      Vertical dashed lines indicate instants when two other rotors were at the same minimum distance from the rotor of interest: four for Rotor~2 in (a1) and two for Rotor~3 in (a2).
      All six instants are indicated in (b) and (c). 
      Gray-shaded regions indicate the two intervals with particularly small minimum rotor separations.
    }
    \floatlabelvspace
    \label{fig:dynamic_switch}
\end{figure}
\begin{figure*}[t]
    \centering
    \includegraphics[width=0.99\linewidth]{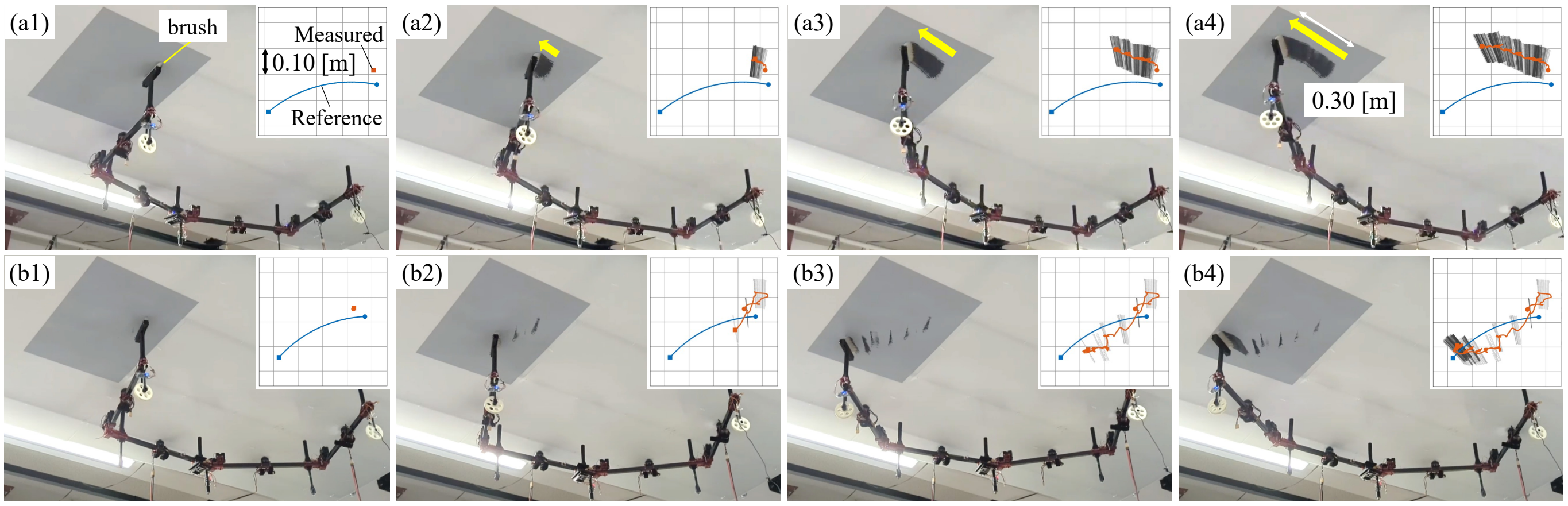}
    \caption{Ceiling-surface painting experiment.
    Painting sequences using (a1)--(a4) the proposed method and (b1)--(b4) the ceiling-effect-only method. 
    The proposed method achieved continuous painting over approximately $0.30~\mathrm{m}$. 
    Insets show the reference (blue) and measured brush-tip trajectories for each trial.
    }
    \floatlabelvspace
    \label{fig:paint_comparison}
\end{figure*}

The proposed method considers, for each rotor, interference only from its nearest rotor.
However, during deformation, two rotors may be located at the same minimum distance from the rotor of interest.
Even in such a case, the method still considers interference from only one of the two rotors, and this approximation may degrade the robot's flight performance.
We therefore examined the robot's position tracking errors around the times at which this condition occurred for Rotor~2 or Rotor~3, as shown in \figref{fig:dynamic_switch}.
This condition occurred four times for Rotor~2 and twice for Rotor~3.
Among these cases, the gray-shaded regions indicate the two intervals with particularly small minimum rotor separations, where the effect of neglecting interference from the other neighboring rotor may be more pronounced.
Neither the horizontal position tracking error $e_{xy}$ nor the altitude tracking error $e_{z}$ exhibited a pronounced increase around these times, including within the gray-shaded regions.
It should be noted, however, that the effect of the nearest-rotor approximation need not appear immediately when two rotors are located at the same minimum distance.
Therefore, this analysis alone is insufficient to establish the general validity of the nearest-rotor approximation, and further investigation is required.

\subsection{Near-Ceiling Manipulation Through Ceiling-Surface Painting}
\label{sec:painting_experiment}

Finally, to demonstrate the applicability of the proposed method to near-ceiling manipulation, we conducted a ceiling-surface painting experiment.
\figref{fig:paint_comparison} shows the painting sequences and resulting painted lines for both methods, with insets showing the reference and measured brush-tip trajectories for each trial.
During the painting task, the RMSE of the altitude tracking error was $1.11\times10^{-2}~\mathrm{m}$ for the ceiling-effect-only method and $8.48\times10^{-3}~\mathrm{m}$ for the proposed method.
With the ceiling-effect-only method, the altitude tracking error caused fluctuations in the vertical position of the brush tip relative to the ceiling surface, resulting in either excessive contact that hindered brush motion or insufficient contact that produced gaps in the painted line (\figref{fig:paint_comparison}(b1)--(b4)).
In contrast, the proposed method suppressed these fluctuations and achieved continuous painting while maintaining contact between the brush and the ceiling surface (\figref{fig:paint_comparison}(a1)--(a4)).
These results demonstrate that the proposed method enables near-ceiling manipulation by maintaining stable altitude tracking. 
However, the proposed-method trial exhibited horizontal deviations of the brush tip from the reference trajectory.
Unlike the ceiling-effect-only trial, in which contact was intermittently lost, the brush remained in contact with the ceiling throughout the proposed-method trial. 
The resulting contact forces, including tangential friction, may have affected the horizontal motion of the robot.

%% file: src/conclusion.tex
\section{CONCLUSION}
\label{sec:conclusion}
In this study, we proposed a thrust-compensation method to enable stable flight of a multilinked aerial robot during deformation near a ceiling despite thrust variations caused by the ceiling effect and rotor-to-rotor interference.
We extended a two-rotor thrust-ratio model accounting for both effects to a multirotor system using a nearest-rotor approximation and used it in a feedforward compensation stage downstream of the existing flight controller to adjust the desired rotor thrusts.
Experiments showed that the proposed method enabled stable flight during deformation at smaller ceiling distances than the conventional methods and improved position tracking accuracy.
Stable flight and position tracking were also maintained during deformation at a desired ceiling distance of approximately $0.13~\mathrm{m}$, even when all three joints were varied simultaneously.
Furthermore, we applied the proposed method to a ceiling-surface painting task and produced a continuous painted line over approximately $0.30~\mathrm{m}$ while maintaining flight.

One direction for future work is to extend the thrust-ratio model by accounting for the effects of multiple neighboring rotors and to validate the resulting model experimentally, since the general validity of the nearest-rotor approximation has not been established in this study.
Another direction is to extend the model to account for rotor-axis inclination. This extension requires additional geometric parameters, including rotor-to-ceiling angles and relative rotor-axis angles, and characterization of their coupled effects with the ceiling effect and rotor-to-rotor interference. The resulting extended model will be applied to multilinked aerial robots with higher degrees of freedom.